\pdfoutput=1
\documentclass[letterpaper]{article} 
\PassOptionsToPackage{table}{xcolor}
\usepackage[ccby]{aaai2027}
\usepackage[hyphens]{url}  
\usepackage{graphicx} 
\usepackage{natbib}  
\usepackage{caption} 
\usepackage{amsmath,amssymb}
\usepackage{algorithm}
\usepackage{algorithmic}
\usepackage{booktabs}
\usepackage[table]{xcolor}
\usepackage{listings}
\usepackage{tcolorbox}
\tcbuselibrary{breakable,listings,skins}

\newtcblisting{agentprompt}{
    enhanced,
    breakable,
    listing only,
    title={Agent Prompt},
    width=\linewidth,
    colback=white,
    colframe=black,
    colbacktitle=black!8,
    coltitle=black,
    fonttitle=\bfseries,
    boxrule=0.5pt,
    titlerule=0.5pt,
    arc=0pt,
    left=5pt,
    right=5pt,
    top=5pt,
    bottom=5pt,
    before skip=6pt,
    after skip=6pt,
    listing options={
        basicstyle=\ttfamily\footnotesize,
        columns=fullflexible,
        keepspaces=true,
        breaklines=true,
        breakatwhitespace=true,
        showstringspaces=false,
        aboveskip=0pt,
        belowskip=0pt
    }
}

\lstdefinestyle{motifpy}{
    language=Python,
    float=!htbp,
    basicstyle=\ttfamily\scriptsize,
    lineskip=-1.5pt,
    keywordstyle=\bfseries,
    commentstyle=\itshape\color{black!55},
    stringstyle=\color{black!70},
    columns=fullflexible,
    keepspaces=true,
    showstringspaces=false,
    breaklines=true,
    breakatwhitespace=true,
    frame=single,
    framesep=3pt,
    rulecolor=\color{black!30},
    xleftmargin=3pt,
    xrightmargin=1pt,
    aboveskip=5pt,
    belowskip=3pt,
    captionpos=b,
    numbers=none,
}

\title{Assemble from Motifs: Efficient Training-Free MILP Instance Generation \\ via Agentic Refinement}

\author{Tianxing Yang, Hua Xu\corresponding}
\affiliations {Department of Computer Science and Technology, Tsinghua University\\ ytx24@mails.tsinghua.edu.cn, xuhua@tsinghua.edu.cn
}

\begin{document}

\maketitle

\begin{abstract}
Mixed-integer linear programming (MILP) instances are essential for developing and evaluating modern solvers, yet real-world datasets are often scarce and limited in coverage. Existing MILP instance generators typically reconstruct problem structures, require class-specific generation algorithms, or synthesize formulation code, thereby coupling structural design with program validity and parameter alignment. We argue that the target of generation should instead be an explicit, compositional generator for an instance class. Based on this insight, we introduce \emph{motifs}, typed and problem-agnostic modeling primitives that construct entity structures, instantiate variable families, and emit groups of linear constraints. Motifs and typed linkers compose into a Motif-DAG, whose parameters and random seeds define an induced instance distribution and whose execution deterministically produces MILP instances. We further propose MIGAR (Motif-based Instance Generation via Agentic Refinement), a training-free framework that refines Motif-DAGs through a Rollout-Propose-Generate loop. \emph{Rollout} uses complementary similarity views and deterministic critics to produce feature-wise discrepancy reports. \emph{Propose} employs a general-purpose coding agent to edit the Motif-DAG and, when necessary, extend its motif, linker, or critic libraries. \emph{Generate} instantiates and evaluates the updated distribution. Across standard and structurally complex ML4CO benchmarks, MIGAR achieves the best or tied-best performance in similarity comparisons. We also demonstrate that the problem instances generated by MIGAR can effectively enhance the learning-based solver.
\end{abstract}

\begin{links}
\link{Code}{https://github.com/thuiar/MIGAR}
\end{links}

\section{Introduction}

Mixed-integer linear programming (MILP) is a general framework for combinatorial optimization, with applications in logistics, scheduling, and energy-system planning \cite{song2018persistent,floudas2005mixed,moreno2015milp}. Modern solver research relies on high-quality MILP instances to train learning-based components \cite{gasse2019exact}, tune solver configurations \cite{hosny2024automatic}, and build learning-oriented benchmarks \cite{gasse2022machine}. These datasets should be diverse while preserving the structural and computational properties of target problems. Yet real-world instances are often costly to collect and difficult to share because of proprietary or privacy-sensitive information \cite{geng2023deep,liu2024milp}. Generating realistic instances from limited references is therefore important for data-driven optimization.

\begin{figure}[t]
    \centering
    \IfFileExists{Figures/pic1.pdf}{%
        \includegraphics[width=0.96\columnwidth]{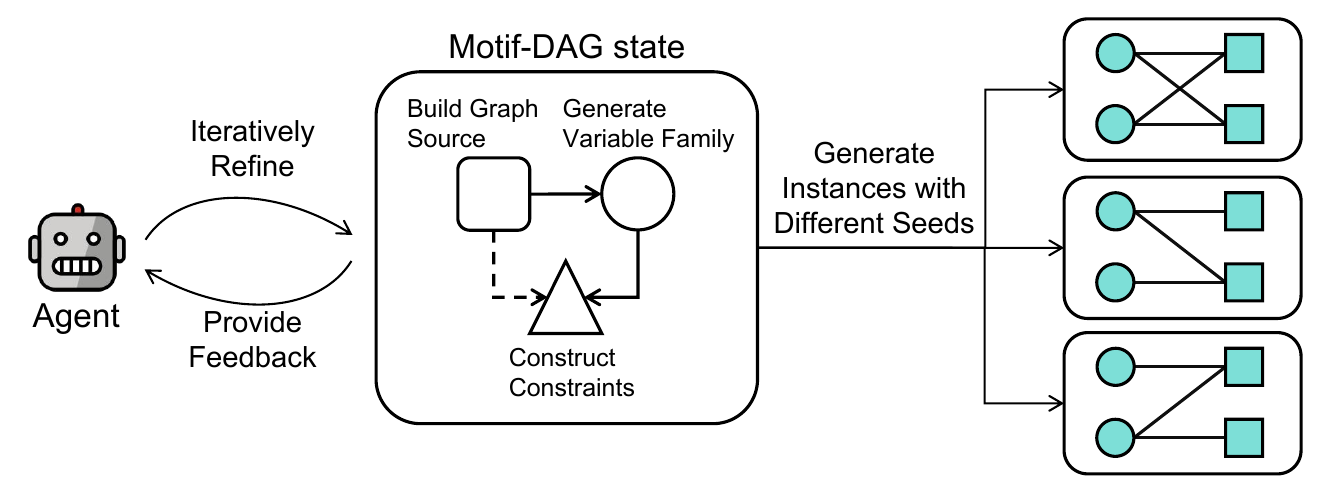}%
    }{%
        \fbox{\parbox[c][1.35in][c]{0.88\columnwidth}{\centering
        \textbf{TODO: Image 1}\\[3pt]
        }}%
    }
    \caption{MIGAR constructs and refines a typed Motif-DAG that serves as an explicit, reusable generator rather than producing only isolated instances.}
    \label{fig:teaser}
\end{figure}

Existing generation methods follow several paradigms. Early approaches used specialized algorithms to construct particular combinatorial problem classes and reformulate them as MILPs \cite{balas2009set,leyton2000towards,bergman2016decision}, or sampled directly in the MILP space from prescribed statistical properties \cite{bowly2020generation}. Learning-based methods instead use neural networks to capture global characteristics and modify the constraints of existing instances \cite{geng2023deep,guo2024acm,yang2024learning}. However, they typically require large datasets and class-specific training, which limits their use in data-scarce settings.

LLM-based methods reduce this training burden by generating, evolving, or retrieving formulation programs. MILP-Evolve performs open-ended evolution over MILP formulations \cite{li2025towards}, whereas MILP-Retrieval uses a learned MILP embedding model to retrieve candidates from a diverse library while controlling instance scale and computational difficulty \cite{yang2025code}. These methods improve convenience and adaptability, but important limitations remain: MILP-Evolve provides limited fine-grained control over generated-instance features and similarity, while MILP-Retrieval is constrained by the coverage and quality of its underlying library.

We address this limitation by changing the object of generation from free-form formulation code to an explicit generator assembled from \emph{motifs}. A motif is a typed, problem-agnostic primitive that encapsulates a local modeling decision, such as constructing an entity structure, instantiating a variable family, or emitting a group of linear constraints. Typed \emph{linkers} transform motif outputs into the structures required by downstream motifs, and their composition forms a directed acyclic graph, which we call a \emph{Motif-DAG}. Given fixed parameters and a random seed, a validated Motif-DAG deterministically produces a well-formed, executable MILP instance through topological execution. Executing the same graph with different seeds induces a distribution of instances that share the same modeling structure. By making graph topology, numerical parameters, and randomness explicit, this representation keeps candidate modifications localized and inspectable rather than diffusing them across free-form programs. Targeted instance generation can thus be formulated as constructing a Motif-DAG whose induced distribution matches a reference dataset.

Building on this representation, we propose MIGAR, a training-free framework that iteratively refines Motif-DAGs through a \emph{Rollout}-\emph{Propose}-\emph{Generate} loop. MIGAR maintains a Motif-DAG and a library of executable critics that diagnose differences between generated and target instances. During \emph{Rollout}, the critics produce feature-level discrepancy reports, while quantitative evaluation metrics measure the similarity between the two instance sets. During \emph{Propose}, a general-purpose coding agent uses these diagnostics to revise the Motif-DAG. The agent may modify existing motifs or linkers and, when necessary, extend the motif, linker, or critic libraries. During \emph{Generate}, the revised graph is executed with multiple random seeds to produce and evaluate a new instance set. Together, these stages move trial and error from unconstrained formulation synthesis to a structured, compositional, and inspectable generator space.

We evaluate MIGAR on standard MILP datasets and structurally complex ML4CO benchmarks \cite{gasse2022machine}. MIGAR achieves state-of-the-art or tied-best similarity on the standard datasets and substantially outperforms existing baselines on the structurally complex datasets. We further demonstrate the practical utility of its generated instances in downstream tasks, including augmenting learning-based solvers and tuning solver configurations.

Our main contributions are summarized as follows:
\begin{itemize}
\item We introduce \emph{motifs}, typed and problem-agnostic modeling primitives that compose with typed linkers into a Motif-DAG. The resulting graph is an explicit generator whose execution under different random seeds induces a distribution of MILP instances.

\item We propose MIGAR, a training-free framework that iteratively refines Motif-DAGs through a \emph{Rollout}-\emph{Propose}-\emph{Generate} loop. MIGAR combines executable critics, textual discrepancy reports, and quantitative metrics to guide a coding agent in editing the graph and extending its component libraries.

\item MIGAR achieves state-of-the-art or tied-best similarity on standard and structurally complex datasets and produces instances that support downstream applications, including learning-based solver augmentation and solver-configuration tuning.
\end{itemize}

\begin{figure*}[t]
    \centering
    \includegraphics[width=0.9\textwidth]{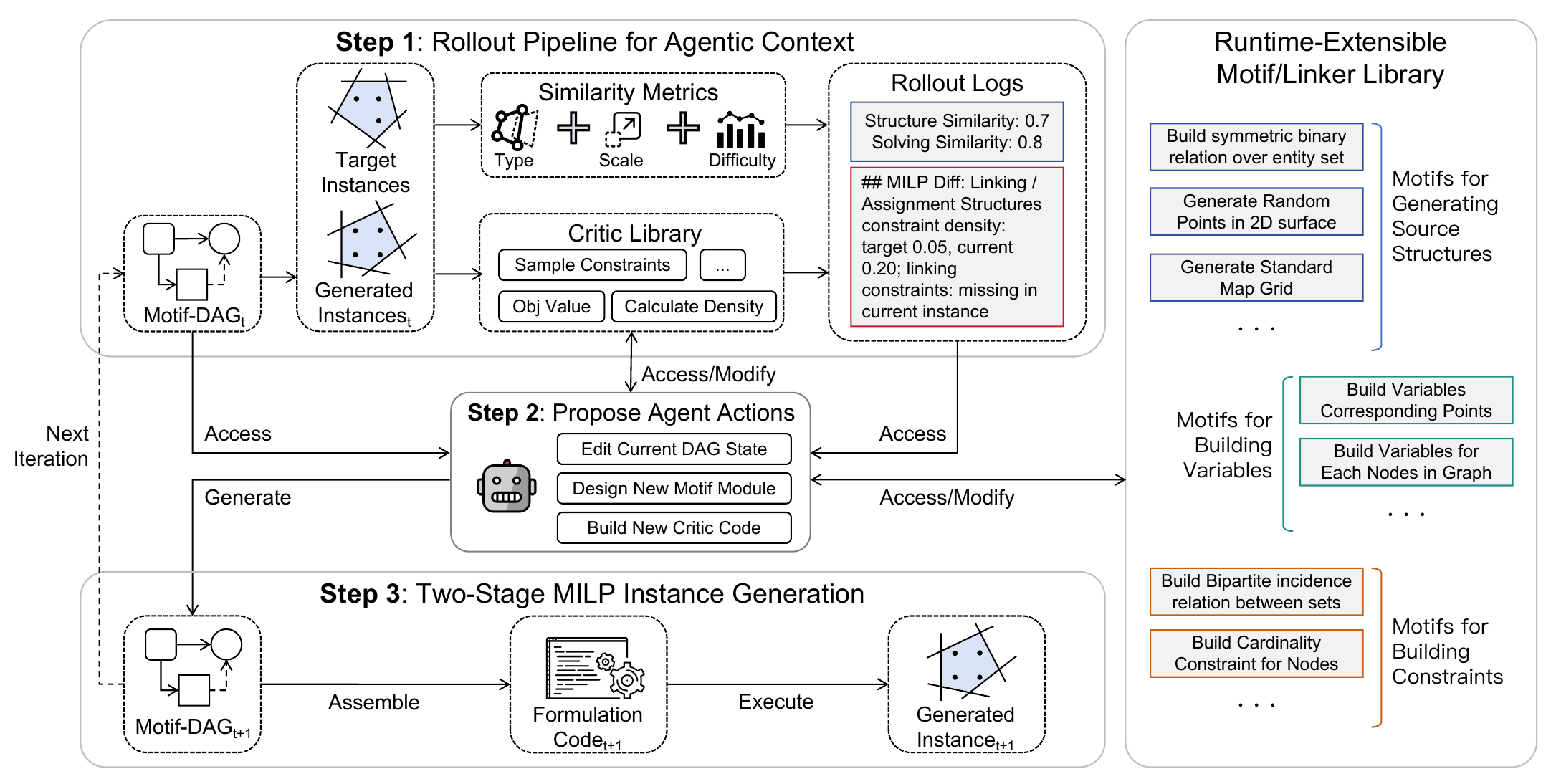}
    \caption{Overview of MIGAR. A Rollout-Propose-Generate loop iteratively refines a typed Motif-DAG. Rollout compares generated and target instances through complementary similarity views and deterministic critics. Propose lets a coding agent edit the current graph and extend the motif, linker, or critic libraries. Generate instantiates and executes the updated graph to sample the next instance set.}
    \label{fig:framework}
\end{figure*}

\section{Related Work}

\subsection{MILP Instance Generation}

Early statistics-based methods generated controllable LP instances from prescribed properties \cite{bowly2020generation}. Learning-based approaches modify variable-constraint bipartite graphs: G2MILP reconstructs masked regions, DIG-MILP adds primal-dual feasibility to a graph VAE, and ACM-MILP edits constraint groups \cite{geng2023deep,wang2024digmilp,guo2024acm}; alternatively, MILP-StuDio recombines extracted constraint-matrix blocks \cite{liu2024milp}. LLM-based methods edit formulation programs: MILP-Evolve mutates code with parameter search and filtering, while MILP-Retrieval retrieves and tunes candidate formulations \cite{li2025towards,yang2025code}. MIGAR instead refines a typed Motif-DAG generator.

\subsection{LLM-based Methods for MILP}

Beyond generation, LLMs aid solver design and modeling. For solvers, LLM-LNS co-evolves neighborhood heuristics and diversification prompts \cite{ye2025large}, LLM4Branch tunes synthesized branching rules via solver feedback \cite{hou2026llm4branch}, and EvoCut evolves symbolic cutting planes preserving reference solutions while eliminating stored LP solutions \cite{yazdani2025evocut}. For modeling, OptiMUS builds and repairs formulations from natural language \cite{ahmaditeshnizi2024optimus}, ORLM and OptMATH fine-tune open models on synthesized data \cite{huang2025orlm,lu2025optmath}, and OptiMind applies error analysis in training and inference \cite{chen2025optimind}. MIGAR instead targets instance generation.

\subsection{Program Search and Environment Design}

MIGAR's \emph{Propose} stage performs evaluator-guided program search, akin to FunSearch \cite{romera2024mathematical} and AlphaEvolve \cite{novikov2025alphaevolve}, which pair LLMs with automated evaluators to evolve functions or codebases. Rather than evolving unconstrained code, MIGAR edits a typed Motif-DAG using critic diagnostics. Searching a parameterized generator also parallels unsupervised environment design (UED), which adapts task distributions to a downstream learner: POET co-evolves environments and agents \cite{wang2019paired}, PAIRED optimizes minimax regret \cite{dennis2020emergent}, and ACCEL mutates a structured level editor under regret \cite{parker2022evolving}, mirroring Motif-DAG edits. Whereas MIGAR matches reference distributions, replacing discrepancy signals with solver regret enables adversarial or curriculum extensions.

\section{Proposed Method}

This section presents MIGAR from its generation objective to its executable representation and iterative refinement procedure. We first formalize targeted MILP instance generation and contrast it with the conventional class-specific paradigm adopted by existing learning-based methods. We then introduce the typed Motif-DAG and define its deterministic instantiation semantics. Finally, we describe the \emph{Rollout}-\emph{Propose}-\emph{Generate} loop in proposed MIGAR.

\subsection{Preliminary}

A mixed-integer linear programming (MILP) instance can be written in the canonical form
\begin{equation}
\label{eq}
\begin{aligned}
\min_{\mathbf{x}\in\mathbb{R}^{n}} \quad
& \mathbf{c}^{\top}\mathbf{x}\\
\mathrm{s.t.}\quad
& \mathbf{A}\mathbf{x}\leq\mathbf{b},\\
& \boldsymbol{\ell}\leq\mathbf{x}\leq\mathbf{u},\\
& x_j\in\mathbb{Z}, \qquad j\in\mathcal{J},
\end{aligned}
\end{equation}
where \(\mathbf{A}\in\mathbb{R}^{m\times n}\), \(\mathbf{b}\in\mathbb{R}^{m}\), and \(\mathbf{c}\in\mathbb{R}^{n}\). The vectors \(\boldsymbol{\ell}\) and \(\mathbf{u}\) specify the variable bounds, and \(\mathcal{J}\subseteq\{1,\ldots,n\}\) indexes the integer variables. Maximization objectives and mixed constraint senses can be converted into Equation~\eqref{eq} through standard transformations, although our representation preserves their original forms during construction. We denote an MILP instance by \(I\).

\noindent\textbf{Definition 3.1 (Targeted MILP Instance Generation).}
Let \(\mathcal{P}=\{p_1,p_2,\ldots,p_N\}\) be a limited collection of reference instances from a target problem class. Targeted MILP instance generation constructs a generator from \(\mathcal{P}\) and uses it to produce a new collection \(\mathcal{Q}'=\{q'_1,q'_2,\ldots,q'_M\}\). Let \(\mathcal{Q}=\{q_1,q_2,\ldots,q_M\}\) be an unseen collection from the same problem class. The goal is for \(\mathcal{Q}'\) to match the structural and computational properties of \(\mathcal{Q}\). The held-out collection \(\mathcal{Q}\) is used only for evaluation and is not available when constructing the generator.

Existing learning-based approaches typically follow a class-specific train-then-generate paradigm \cite{geng2023deep,guo2024acm,yang2024learning}. They train a generative model \(\Theta_{\mathcal{P}}\) on \(\mathcal{P}\) and then sample \(\mathcal{Q}'\) from the trained model. Consequently, adapting the generator to another problem class generally requires training a new set of model parameters.

MIGAR instead reformulates targeted MILP instance generation as the construction of a Motif-DAG. Given \(\mathcal{P}\), MIGAR searches for a valid Motif-DAG \(D^\star\) and executes it with different random seeds to produce \(\mathcal{Q}'\). This shifts the object of generation from problem-class-specific learned parameters to an explicit and reusable MILP generator. The next subsection defines the Motif-DAG representation and its instantiation semantics.

\subsection{Motif-DAG Intermediate Representation}

MIGAR represents an MILP generator as a \emph{Motif-DAG}, an executable directed acyclic graph composed of reusable local modeling operators. Unlike monolithic formulation code, a Motif-DAG explicitly separates intermediate structures, variable families, and constraint groups, enabling the agent to refine a generator through localized edits. 

Components communicate through typed ports. A port $p=(a,\tau)$ consists of a name $a$ and an object type $\tau$, such as $\mathsf{Graph}$, $\mathsf{VarFamily}$, or $\mathsf{SupportMap}$. During instantiation, all components share a context $C$ that stores intermediate objects and the model elements constructed so far, including variables, objective terms, and constraints.

\noindent\textbf{Definition 3.2 (Motif).}
A \emph{motif} is a contract-defined local modeling operator
\begin{equation}
\label{eq:motif-contract}
m=
\left(
\boldsymbol{\theta}_m,
\xi_m,
\mathcal{P}^{\mathrm{in}}_m,
\mathcal{P}^{\mathrm{out}}_m,
\mathsf{validate}_m,
\mathsf{emit}_m
\right),
\end{equation}
where $\boldsymbol{\theta}_m$ contains structural and numerical parameters, $\xi_m$ is an optional random seed, and $\mathcal{P}^{\mathrm{in}}_m$ and $\mathcal{P}^{\mathrm{out}}_m$ are typed input and output ports. After validating its inputs, the motif performs
\begin{equation}
\label{eq:motif-emission}
\left(
\mathbf{z}^{\mathrm{out}}_m,C'
\right)
=
\mathsf{emit}_m
\left(
\mathbf{z}^{\mathrm{in}}_m,C;
\boldsymbol{\theta}_m,\xi_m
\right).
\end{equation}
The emission function may publish intermediate objects and register variables, objective terms, or constraints in $C$. Source motifs construct combinatorial structures, variable motifs create indexed variable families, and constraint motifs emit groups of linear constraints. For fixed inputs, parameters, seeds, and software environment, motif emission is deterministic.

\noindent\textbf{Definition 3.3 (Linker).}
A \emph{linker} is a typed adapter that transforms or aligns upstream outputs for downstream motifs:
\begin{equation}
\label{eq:linker-transformation}
\left(
\mathbf{z}^{\mathrm{out}}_\ell,C'
\right)
=
\mathsf{link}_\ell
\left(
\mathbf{z}^{\mathrm{in}}_\ell,C;
\boldsymbol{\theta}_\ell
\right).
\end{equation}
Linkers make independently defined motifs composable by constructing the relations required by their interfaces. For example, a linker may convert a graph into an edge-indexed support map or associate each constraint entity with its participating variables. A pure linker only reorganizes intermediate objects, whereas a coupling linker may also register relations between variable families.

\noindent\textbf{Definition 3.4 (Motif-DAG).}
A \emph{Motif-DAG} is a parameterized dependency graph
\begin{equation}
\label{eq:motif-dag}
D=
\left(
\mathcal{N}_M,
\mathcal{N}_L,
\mathcal{E},
\boldsymbol{\theta}
\right),
\end{equation}
where $\mathcal{N}_M$ and $\mathcal{N}_L$ are the motif and linker nodes, $\mathcal{E}$ connects named output ports to compatible input ports, and $\boldsymbol{\theta}$ collects all component parameters. An output may be consumed by multiple downstream nodes, allowing intermediate structures to be reused.

A Motif-DAG is valid if every required input has a unique producer, the dependency graph is acyclic, connected ports have compatible types, and all component-level validation checks succeed. Port compatibility is checked when components access and publish objects rather than through a separate complete static type system.

\paragraph{Motif-DAG Instantiation.}
Given a valid Motif-DAG $D$, a seed assignment $\boldsymbol{\xi}$, and a deterministic topological order $\pi=(v_1,\ldots,v_T)$, instantiation begins with an empty context $C_0$. Each node resolves its inputs from its predecessors and updates the context according to Equation~\eqref{eq:motif-emission} or Equation~\eqref{eq:linker-transformation}. After all nodes have been executed, the accumulated model elements are assembled as
\begin{equation}
\label{eq:motif-dag-instantiation}
\mathsf{Inst}(D;\boldsymbol{\xi})
=
\mathsf{Assemble}(C_T).
\end{equation}
The candidate is rejected if any port access, validation, execution, or assembly step fails.

\begin{figure}[t]
    \centering
    \IfFileExists{Figures/motif-example.pdf}{%
        \includegraphics[width=\columnwidth]{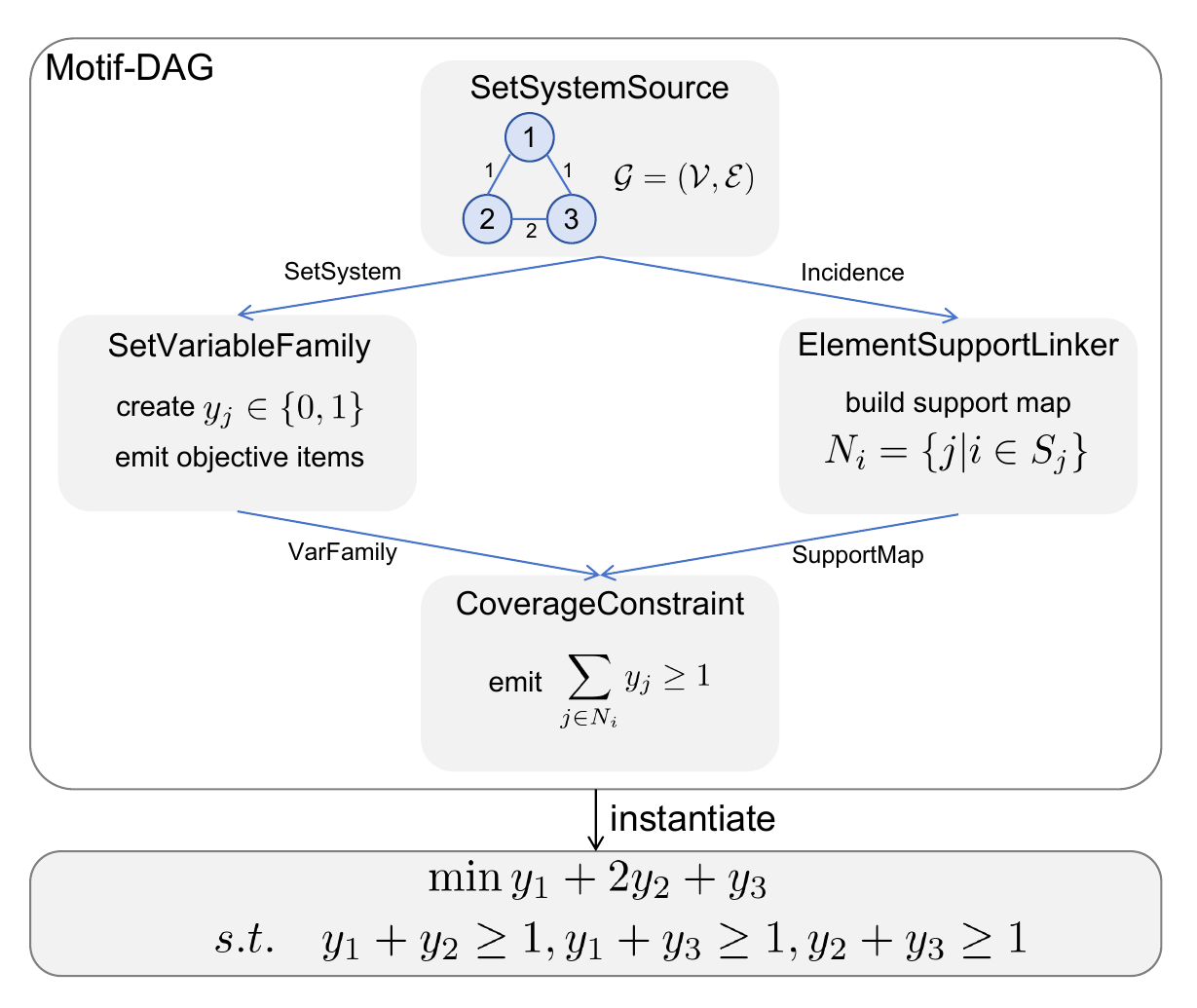}%
    }{%
        \fbox{%
            \parbox[c][1.65in][c]{0.88\columnwidth}{%
                \centering
                \textbf{TODO: Set-Covering Motif-DAG}\\[5pt]
                SetSystemSource\\
                $\swarrow \qquad \searrow$\\
                SetVariableFamily \qquad ElementSupportLinker\\
                $\searrow \qquad \swarrow$\\
                CoverageConstraint
            }%
        }%
    }
    \caption{
    An example Motif-DAG for set covering. A source motif publishes a set
    system and its costs. A variable motif creates one binary variable per
    candidate set, while a linker groups the variables that cover each
    element. A constraint motif then emits one covering constraint per
    element.
    }
    \label{fig:motif-dag-example}
\end{figure}

\paragraph{Running Example.}
Figure~\ref{fig:motif-dag-example} illustrates a set-covering generator. Consider the universe $\mathcal{U}=\{1,2,3\}$ and candidate sets
\[
S_1=\{1,2\},\qquad
S_2=\{2,3\},\qquad
S_3=\{1,3\},
\]
with costs $c=(1,2,1)$. The $\mathsf{SetSystemSource}$ motif publishes the set system, incidence relation, and costs. The $\mathsf{SetVariableFamily}$ motif creates $y_j\in\{0,1\}$ for each set $S_j$ and contributes
\[
\min\; y_1+2y_2+y_3.
\]

The $\mathsf{ElementSupportLinker}$ converts the incidence relation into the support map
\[
\mathcal{N}(i)=\{j:i\in S_j\},
\]
and the $\mathsf{CoverageConstraint}$ motif emits
\[
\sum_{j\in\mathcal{N}(i)}y_j\geq1,
\qquad i\in\mathcal{U}.
\]
For example, $\mathcal{N}(2)=\{1,2\}$ produces $y_1+y_2\geq1$. The same variable and constraint motifs can be reused for other set systems, while the source motif and support map determine the size and sparsity of the resulting formulation.

\subsection{Agentic Loop for MILP Instance Generation}

MIGAR iteratively refines a Motif-DAG through a \emph{Rollout--Propose--Generate} loop. Given diagnostic references $\mathcal{R}^{\mathrm{crit}}$, validation references $\mathcal{R}^{\mathrm{val}}$, and a fixed seed batch $\Xi=\{\boldsymbol{\xi}_k\}_{k=1}^{K}$, each iteration produces exactly one successor generator. The state at iteration $t$ is
\begin{equation}
\Omega_t=
\left(
D_t,\mathcal{B}_t,\mathcal{X}_t,\mathbf{s}_t,\mathcal{H}_t
\right),
\end{equation}
where $D_t$ is the current Motif-DAG, $\mathcal{B}_t$ contains the motif, linker, and critic libraries, $\mathcal{X}_t$ is the generated instance set, $\mathbf{s}_t$ is its validation score vector, and $\mathcal{H}_t$ records previous edits and evaluations. Using the same seeds and validation references across iterations ensures that the resulting scores are directly comparable.

\begin{algorithm}[tb]
\caption{Rollout--Propose--Generate refinement}
\label{alg:rpg}
\textbf{Input}: diagnostic references $\mathcal{R}^{\mathrm{crit}}$, validation references $\mathcal{R}^{\mathrm{val}}$, initial Motif-DAG $D_0$, initial libraries $\mathcal{B}_0$, fixed seed batch $\Xi$, and iteration budget $T$\\
\textbf{Output}: selected Motif-DAG $D_{t^\star}$
\begin{algorithmic}[1]
\STATE $(\mathcal{X}_0,\mathbf{s}_0)
\leftarrow
\mathsf{Generate}(D_0,\Xi;\mathcal{R}^{\mathrm{val}})$
\STATE Initialize $\mathcal{H}_0$ and $\Omega_0$
\FOR{$t=0,\ldots,T-1$}
    \STATE $\mathbf{r}_t
    \leftarrow
    \mathsf{Rollout}
    (\mathcal{R}^{\mathrm{crit}},\mathcal{X}_t,D_t,\mathbf{s}_t;\mathcal{B}_t)$
    \STATE $(\widehat{D}_{t+1},\mathcal{B}_{t+1})
    \leftarrow
    \mathsf{AgentPropose}(\Omega_t,\mathbf{r}_t)$
    \STATE $D_{t+1}
    \leftarrow
    \mathsf{CheckGraph}(\widehat{D}_{t+1},D_t;\mathcal{B}_{t+1})$
    \STATE $(\mathcal{X}_{t+1},\mathbf{s}_{t+1})
    \leftarrow
    \mathsf{Generate}(D_{t+1},\Xi;\mathcal{R}^{\mathrm{val}})$
    \STATE $\mathcal{H}_{t+1}
    \leftarrow
    \mathsf{Log}(\mathcal{H}_t,\text{edit, checks, diagnostics, scores})$
    \STATE Update $\Omega_{t+1}$
\ENDFOR
\STATE $t^\star
\leftarrow
\arg\max_{t\in\{0,\ldots,T\}}s_{t,\mathrm{overall}}$
\RETURN $D_{t^\star}$
\end{algorithmic}
\end{algorithm}

\paragraph{Step 1: Rollout.}
Rollout diagnoses the discrepancy between the generated instances $\mathcal{X}_t$ and the target references without modifying the generator.
The critics in $\mathcal{B}_t$ examine the current Motif-DAG, generated instances, validation scores, and statistics computed from $\mathcal{R}^{\mathrm{crit}}$.
Each critic in $\mathcal{B}_t$ is an executable Python program implemented using PySCIPOpt \cite{MaherMiltenbergerPedrosoRehfeldtSchwarzSerrano2016}. The critic loads two MILP instances—typically a generated instance from $\mathcal{X}_t$ and a target instance from $\mathcal{R}^{\mathrm{crit}}$—and outputs a textual report describing their differences.
They produce feature-level diagnostic reports $\mathbf{r}_t$, such as mismatches in graph structure, coefficient distributions, constraint density, or solving behavior. The critics are read-only and do not affect the official scores computed on $\mathcal{R}^{\mathrm{val}}$.

\paragraph{Step 2: Propose.}
The coding agent receives the current state $\Omega_t$ and diagnostic reports $\mathbf{r}_t$, and proposes one successor generator. It may adjust component parameters, add or remove nodes, rewire ports, replace existing components, or implement new motifs, linkers, and critics when the current library is insufficient. The proposed graph and any newly introduced components are checked for importability, contract compliance, port compatibility, and successful instantiation. 

\paragraph{Step 3: Generate.}
Generate executes the accepted Motif-DAG once for each seed in $\Xi$, producing $\mathcal{X}_{t+1}$. It then evaluates these instances against $\mathcal{R}^{\mathrm{val}}$ to obtain $\mathbf{s}_{t+1}$ and updates the iteration history. MIGAR always passes the resulting state to the next iteration, even when its score decreases; it does not branch or perform an intermediate keep-best rollback. After $T$ iterations, the Motif-DAG with the highest recorded overall validation score is returned.


\section{Experiments}

In this section, we evaluate the quality of the MILP instances generated by MIGAR and assess its effectiveness in downstream tasks. Specifically, we consider two tasks: improving learning-based MILP solver and tuning Gurobi hyperparameters. All experiments were conducted on a machine equipped with an Intel Xeon 8375C CPU, and all MILP instances were solved using Gurobi 12.0.3 with a single solver thread. \emph{Further details on the datasets, baselines, evaluation metrics, and additional experimental results are provided in the technical appendix.}

\begin{table*}[t]
    \centering
    \caption{Main comparison across the standard and structurally complex datasets. Panels (a) and (b) report structural and embedding similarities, where higher is better. Panel (c) reports mean solving time and branch-and-bound nodes, where values closer to the reference row indicate better hardness matching. The \mbox{-S} suffix marks data-sufficient variants. For the G2MILP and ACM-MILP variants on WA and Anonymous, a hyphen indicates that training ran out of GPU memory because the instances are too large. Each experiment was run three times to report the mean and variance.}
    \label{tab:main-results}
    \small
    \setlength{\tabcolsep}{5.0pt}
    \begin{tabular}{lrrrrrr}
        \toprule
        \multicolumn{7}{@{}l}{\textit{(a) Standard datasets}} \\
        \addlinespace[2pt]
        & \multicolumn{2}{c}{IS} & \multicolumn{2}{c}{SC} & \multicolumn{2}{c}{CA} \\
        \cmidrule(lr){2-3}\cmidrule(lr){4-5}\cmidrule(lr){6-7}
        Method & Structural $\uparrow$ & Embedding $\uparrow$ & Structural $\uparrow$ & Embedding $\uparrow$ & Structural $\uparrow$ & Embedding $\uparrow$ \\
        \midrule
        Bowly          & $0.319\pm0.015$ & $0.324\pm0.032$ & $0.451\pm0.019$ & $0.208\pm0.025$ & $0.672\pm0.025$ & $0.141\pm0.009$ \\
        G2MILP         & $0.839\pm0.022$ & $0.937\pm0.015$ & $0.735\pm0.023$ & $0.779\pm0.014$ & $0.939\pm0.007$ & $0.964\pm0.005$ \\
        G2MILP-S       & $0.947\pm0.010$ & $0.937\pm0.008$ & $0.712\pm0.019$ & $0.775\pm0.021$ & $0.996\pm0.001$ & $0.963\pm0.005$ \\
        ACM-MILP       & $0.656\pm0.022$ & $0.936\pm0.009$ & $0.642\pm0.027$ & $0.773\pm0.012$ & $0.700\pm0.018$ & $0.970\pm0.008$ \\
        ACM-MILP-S     & $0.668\pm0.013$ & $0.939\pm0.007$ & $0.893\pm0.016$ & $0.776\pm0.006$ & $0.984\pm0.003$ & $0.970\pm0.007$ \\
        \midrule
        \rowcolor{red!10}
        \textbf{MIGAR (ours)} & $0.988\pm0.004$ & $0.986\pm0.006$ & $0.910\pm0.009$ & $0.968\pm0.004$ & $0.984\pm0.004$ & $0.970\pm0.004$ \\
        \addlinespace[4pt]
        \midrule
        \multicolumn{7}{@{}l}{\textit{(b) Structurally complex datasets}} \\
        \addlinespace[2pt]
        & \multicolumn{2}{c}{IP} & \multicolumn{2}{c}{WA} & \multicolumn{2}{c}{Anonymous} \\
        \cmidrule(lr){2-3}\cmidrule(lr){4-5}\cmidrule(lr){6-7}
        Method & Structural $\uparrow$ & Embedding $\uparrow$ & Structural $\uparrow$ & Embedding $\uparrow$ & Structural $\uparrow$ & Embedding $\uparrow$ \\
        \midrule
        Bowly          & $0.115\pm0.014$ & $0.327\pm0.022$ & $0.324\pm0.028$ & $0.191\pm0.030$ & $0.271\pm0.019$ & $0.215\pm0.021$ \\
        G2MILP         & $0.209\pm0.012$ & $0.557\pm0.008$ & - & - & - & - \\
        G2MILP-S       & $0.241\pm0.025$ & $0.801\pm0.016$ & - & - & - & - \\
        ACM-MILP       & $0.131\pm0.017$ & $0.545\pm0.013$ & - & - & - & - \\
        ACM-MILP-S     & $0.103\pm0.015$ & $0.804\pm0.023$ & - & - & - & - \\
        \midrule
        \rowcolor{red!10}
        \textbf{MIGAR (ours)} & $0.984\pm0.006$ & $0.995\pm0.002$ & $0.929\pm0.009$ & $0.974\pm0.011$ & $0.930\pm0.017$ & $0.761\pm0.019$ \\
        \addlinespace[4pt]
        \midrule
        \multicolumn{7}{@{}l}{\textit{(c) Computational hardness on standard datasets}} \\
        \addlinespace[2pt]
        & \multicolumn{2}{c}{IS} & \multicolumn{2}{c}{SC} & \multicolumn{2}{c}{CA} \\
        \cmidrule(lr){2-3}\cmidrule(lr){4-5}\cmidrule(lr){6-7}
        Method & Time (s) & B\&B nodes & Time (s) & B\&B nodes & Time (s) & B\&B nodes \\
        \midrule
        \textit{Reference} & 0.307 & 14.0  & 1.731 & 638.9  & 0.657 & 295.9 \\
        \addlinespace[1pt]
        Bowly          & $0.003\pm0.001$ & $0.0\pm0.0$   & $0.012\pm0.002$ & $0.0\pm0.0$    & $0.006\pm0.002$ & $0.0\pm0.0$   \\
        G2MILP         & $2.805\pm0.127$ & $424.4\pm21.4$ & $1.991\pm0.089$ & $675.1\pm19.1$  & $0.911\pm0.017$ & $406.1\pm6.2$ \\
        G2MILP-S       & $0.185\pm0.014$ & $8.4\pm1.6$   & $2.068\pm0.064$ & $947.4\pm12.3$  & $1.117\pm0.045$ & $817.1\pm11.3$ \\
        ACM-MILP       & $0.152\pm0.009$ & $1.0\pm0.0$   & $3.010\pm0.078$ & $1122.0\pm7.9$ & $0.545\pm0.019$ & $247.5\pm6.7$ \\
        ACM-MILP-S     & $0.320\pm0.022$ & $18.1\pm2.2$  & $1.823\pm0.056$ & $673.0\pm10.4$  & $0.696\pm0.029$ & $419.7\pm9.4$ \\
        \midrule
        \rowcolor{red!10}
        \textbf{MIGAR (ours)} & $0.312\pm0.021$ & $12.2\pm2.6$ & $1.769\pm0.060$ & $659.1\pm12.6$  & $0.672\pm0.025$ & $312.3\pm8.1$ \\
        \bottomrule
    \end{tabular}
\end{table*}

\subsection{Experimental Setups}

\paragraph{Baselines}
We compare our method against two categories of baseline methods. The first category includes the heuristic generator Bowly \citep{bowly2020generation}, which constructs MILP instances from scratch based on controllable statistical distributions; we tune its parameters to match the statistics of the reference set. The second category comprises learning-based generators, specifically the open-source SOTA methods G2MILP \citep{geng2023deep} and ACM-MILP \citep{guo2024acm}. For learning-based methods, we set the replacement ratio $\eta=0.1$, corresponding to a reconstruction of 10\% of the constraints. We do not compare against MILP-FBGen~\citep{zhang2024milp} and MILP-StuDio~\citep{liu2024milp} as their implementation is not publicly available, and we likewise omit MILP-Evolve~\citep{li2025towards} as it generates a diverse MILP dataset whereas MIGAR addresses the distinct task of targeted MILP instance generation.

\paragraph{Datasets}
For the main experiments, we use three standard MILP problem classes: Maximum Independent Set (MIS) \citep{bergman2016decision}, Set Covering (SC) \citep{balas2009set}, and Combinatorial Auction (CA) \citep{leyton2000towards}. The generation procedures for these datasets are consistent with prior studies \citep{gasse2019exact}. To evaluate performance on problems with more complex structures, we additionally use three datasets from the NeurIPS 2021 ML4CO competition \cite{gasse2022machine}: Item Placement (IP), Workload Apportionment (WA), and Anonymous. To simulate data-scarce settings, we restrict the reference set (or training set for learning-based method) to only 50 instances for each problem class. For the learning-based baselines, we also report results obtained using a larger training set of 1,000 instances, thereby reproducing the data-sufficient conditions used in their original experimental settings. We denote these variants as G2MILP-S and ACM-MILP-S. For all datasets, the reference and test sets are constructed using disjoint splits.

\paragraph{Metrics}
We assess the similarity between generated and reference instances across three dimensions:
\begin{itemize}
    \item \textbf{Structural Similarity}: Following prior work \citep{geng2023deep}, we represent MILP instances as variable-constraint bipartite graphs and compute distributional similarity based on 11 classical graph statistics.
    \item \textbf{Embedding Similarity}: To capture semantic proximity beyond surface-level statistics, we employ a pretrained MILP embedding model \citep{yang2025code} to measure distances between instances within the latent embedding space.
    \item \textbf{Computational Hardness}: For IS, SC, and CA, we additionally  evaluate the solving difficulty using the Gurobi solver \citep{gurobi}. Consistent with established protocols \citep{guo2024acm}, we report both the average solving time and the number of branching nodes for the generated and reference sets.
\end{itemize}

\paragraph{Implementation Details} 
We use Claude Code as the agent harness for the Propose stage. Across all problem classes, MIGAR uses a fixed initial Motif-DAG and Critic Library. In the main experiments, MIGAR employs Claude Opus 4.8 as the underlying LLM and performs 10 iterations of the Rollout–Propose–Generate cycle. After the Generate stage of each iteration, we evaluate the structural similarity between the generated instances and the reference set. Upon completion of the 10 iterations, we select the iteration with the highest structural similarity and compare its generated instances against the test set.

\subsection{Main Results}

Table~\ref{tab:main-results} shows that MIGAR achieves the best or tied-best score in five of the six similarity columns on the standard datasets. Relative to the strongest baseline, its structural/embedding gains are \(0.041/0.047\) on IS and \(0.017/0.189\) on SC. On CA, it matches the best embedding score of \(0.970\) and trails the best structural score by only \(0.012\), showing consistent gains across graph statistics and learned representations. On the structurally complex datasets, similarity on IP rises from \(0.241/0.804\) to \(0.984/0.995\). MIGAR also obtains \(0.929/0.974\) on WA and \(0.930/0.761\) on Anonymous, exceeding Bowly by \(0.605/0.783\) and \(0.659/0.546\), respectively. G2MILP and ACM-MILP are unavailable on WA and Anonymous because training exceeds GPU memory.

MIGAR also best matches the computational hardness of the standard references. Its solving-time deviations are \(1.6\%\), \(2.2\%\), and \(2.3\%\) on IS, SC, and CA, while the corresponding branch-and-bound node deviations are \(12.9\%\), \(3.2\%\), and \(5.5\%\). It is closest to the reference in all six solver-statistic columns.

\subsection{Results on Downstream Tasks}

We next test whether distribution matching transfers to two practical uses of generated data: configuring a conventional solver and training a learning-based solver.

\begin{table}[h]
    \centering
    \caption{Average Gurobi solving time in seconds after hyperparameter tuning on generated instances. Lower is better, and the best result for each dataset is bold. Default applies Gurobi without tuning.}
    \label{tab:gurobi-tuning}
    \resizebox{0.46\textwidth}{!}{
    \begin{tabular}{lccc}
        \toprule
        Method & IS $\downarrow$ & SC $\downarrow$ & CA $\downarrow$ \\
        \midrule
        Default    & \(1.004\pm0.021\) & \(6.651\pm0.009\) & \(0.895\pm0.014\) \\
        G2MILP     & \(0.210\pm0.004\) & \(\mathbf{0.838\pm0.035}\) & \(0.151\pm0.002\) \\
        G2MILP-S   & \(0.203\pm0.005\) & \(0.842\pm0.027\) & \(0.149\pm0.005\) \\
        ACM-MILP   & \(0.252\pm0.032\) & \(1.027\pm0.016\) & \(0.143\pm0.004\) \\
        ACM-MILP-S & \(0.206\pm0.025\) & \(0.974\pm0.030\) & \(0.142\pm0.007\) \\
        \midrule
        \rowcolor{red!10}
        \textbf{MIGAR (ours)} & \(\mathbf{0.189\pm0.026}\) & \(0.901\pm0.045\) & \(\mathbf{0.129\pm0.017}\) \\
        \bottomrule
    \end{tabular}
    }
\end{table}

\paragraph{Gurobi Hyperparameter Tuning}
We use SMAC3 \cite{lindauer2022smac3} to search over Gurobi configurations with a budget of 200 distinct trials. For each generator, the tuner receives 50 generated instances, selects one configuration, and evaluates it by solving 1,000 held-out reference instances. As shown in Table~\ref{tab:gurobi-tuning}, MIGAR produces the shortest average solving time on IS and CA. Relative to the strongest non-MIGAR generator in each column, it reduces time from \(0.203\) to \(0.189\) seconds on IS (\(6.9\%\)) and from \(0.142\) to \(0.129\) seconds on CA (\(9.2\%\)). On SC, MIGAR reaches \(0.901\) seconds but is outperformed by G2MILP and G2MILP-S at \(0.838\) and \(0.842\) seconds.

\begin{table}[h]
    \centering
    \caption{Predict-and-Search solving metric after training on generated instances. Lower is better, and the best result for each dataset is bold.}
    \label{tab:predict-search}
    \resizebox{0.46\textwidth}{!}{
    \begin{tabular}{lccc}
        \toprule
        Method & IS $\downarrow$ & SC $\downarrow$ & CA $\downarrow$ \\
        \midrule
        G2MILP     & $0.255\pm0.024$ & $2.235\pm0.017$ & $0.533\pm0.015$ \\
        G2MILP-S   & $0.251\pm0.019$ & $2.217\pm0.012$ & $0.529\pm0.031$ \\
        ACM-MILP   & $0.256\pm0.020$ & $2.240\pm0.019$ & $0.525\pm0.022$ \\
        ACM-MILP-S & $0.247\pm0.019$ & $2.231\pm0.018$ & $0.525\pm0.020$ \\
        \midrule
        \rowcolor{red!10}
        \textbf{MIGAR (ours)} & $\mathbf{0.232\pm0.011}$ & $\mathbf{2.185\pm0.024}$ & $\mathbf{0.509\pm0.015}$ \\
        \bottomrule
    \end{tabular}
    }
\end{table}

\paragraph{Predict-and-Search}
Predict-and-Search (PS) \cite{han2023gnn} first predicts a partial variable assignment with a graph neural network and then searches a solver neighborhood around that prediction. For each generator and problem class, we train PS on 1,000 generated instances and evaluate the trained model on held-out reference instances. Table~\ref{tab:predict-search} shows that MIGAR obtains the lowest solving metric on all three datasets. Compared with the strongest baseline in each column, it reduces the metric by \(6.1\%\) on IS, \(1.4\%\) on SC, and \(3.0\%\) on CA. These consistent numerical gains suggest that the induced instance distributions provide useful training data for a learned downstream solver.

\subsection{Ablation Study}

To examine the effectiveness of the proposed Motif-DAG representation and the contribution of the rollout stage, we conduct two ablation studies. In the w/o Motif-DAG variant, we replace modifications to the Motif-DAG with direct modifications to a single formulation program, following the approach in \cite{li2025towards}. In the w/o Rollout variant, we remove the rollout stage, such that the agent receives no rollout-derived context when modifying the Motif-DAG. We report the mean structural similarity across the three standard datasets.

\begin{table}[h]
    \centering
    \caption{Ablation Study on MIGAR components.}
    \label{tab:ablation}
    \resizebox{0.4\textwidth}{!}{
    \begin{tabular}{lcc}
        \toprule
        Method & Structural $\uparrow$ & Embedding $\uparrow$ \\
        \midrule
        w/o Motif-DAG     & $0.919\pm0.032$ & $0.928\pm0.025$  \\
        w/o Rollout   & $0.391\pm0.075$ & $0.458\pm0.092$  \\
        \midrule
        \rowcolor{red!10}
        \textbf{MIGAR (ours)} & $\mathbf{0.961\pm0.014}$ & $\mathbf{0.975\pm0.012}$ \\
        \bottomrule
    \end{tabular}
    }
\end{table}

As shown in Table \ref{tab:ablation}, replacing the Motif-DAG with canonical MILP formulation code leads to a small but consistent performance degradation. Removing the rollout stage results in a substantial performance drop relative to the full method, indicating that the information produced during rollout provides important guidance for the agent when modifying the Motif-DAG.

\begin{figure}[h]
    \centering
    \IfFileExists{Figures/iter-num.pdf}{%
        \includegraphics[width=0.96\columnwidth]{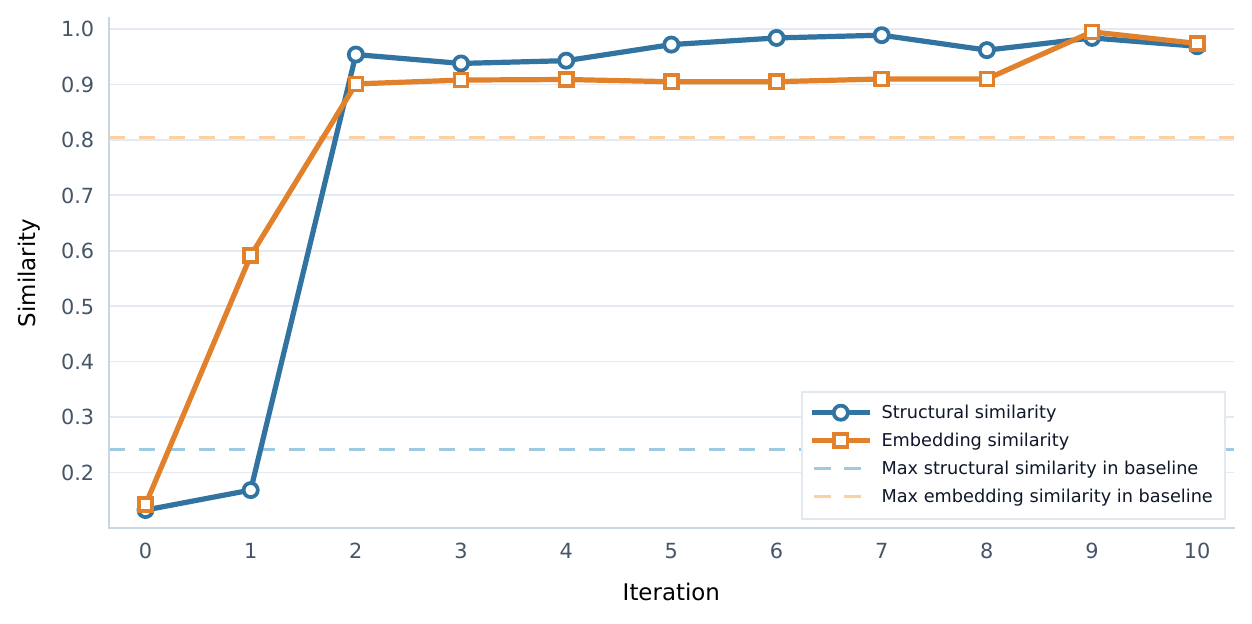}%
    }{%
        \fbox{\parbox[c][1.35in][c]{0.88\columnwidth}{\centering
        \textbf{TODO: Image 1}\\[3pt]
        }}%
    }
    \caption{Similarity results at different iteration round.}
    \label{fig:iter-round}
\end{figure}

Figure \ref{fig:iter-round} shows the results of MIGAR at different iteration rounds, using the Item Placement problem as an example. As can be seen from the figure, high overall performance is achieved after just two iterations. More experimental results can be found in the technical appendix.

\section{Conclusion}

This paper presented MIGAR, a training-free framework for generating MILP instances from limited reference data through the iterative refinement of an explicit Motif-DAG. 
Experimental results demonstrate that the instances generated by MIGAR closely match the target distributions and can be effectively applied to a range of downstream tasks. Our approach offers a new avenue for advancing data-driven operations research through controllable and reusable MILP instance generation.
\FloatBarrier

\clearpage
\appendix
\twocolumn[{%
    \begin{center}
        {\LARGE\bfseries Technical Appendix\par}
    \end{center}
    \vskip 1.5em
}]

\section{Implementation Details}

\subsection{Initial State of MIGAR}

All six problem classes use the same initialization. Before the first
\emph{Generate} step, MIGAR places a fixed Motif-DAG \(D_0\) and a compact,
problem-agnostic component library \(\mathcal{B}_0\) in the iteration-zero
workspace. Neither the graph nor the library is tailored to a target class.
Only the diagnostic references and enabled evaluation views vary across
experiments; class-specific adaptation occurs entirely through the subsequent
\emph{Rollout-Propose-Generate} iterations.

\paragraph{Motif-DAG.}
The initial Motif-DAG is a four-node simple generator. A
\(\mathsf{RelationSource}\) samples an undirected Erd\H{o}s--R\'enyi graph with
12 vertices and edge probability \(0.2\). An
\(\mathsf{EntityVariableFamily}\) creates one binary variable per vertex, an
\(\mathsf{EdgeGroupLinker}\) converts each edge into a support group, and a
\(\mathsf{GroupAggregateConstraint}\) emits one exclusion constraint per edge:
\begin{equation}
\label{eq:initial-motif-dag}
\begin{aligned}
G_{\xi} &\sim G(12,0.2), \\
\max_{\mathbf{x}} \quad & \sum_{v\in V} x_v \\
\mathrm{s.t.}\quad & x_u+x_v\leq 1,
&& \forall\{u,v\}\in E_{\xi}, \\
& x_v\in\{0,1\},
&& \forall v\in V.
\end{aligned}
\end{equation}
Thus, each initial instance has 12 binary variables and an expected
\(13.2\) constraints. This graph is used for every target class as an
executable scaffold rather than a class-matched warm start.

The initial library contains five motifs and three linkers. The active graph
uses three motifs and one linker, while the remaining components are available
for recomposition; the coding agent may also implement new components when
needed. In the main experiments, MIGAR generates \(K=50\) instances using seeds
\(0,\ldots,49\). The same seed schedule is reused after every edit to reduce
variation unrelated to changes in the generator.

\paragraph{Critic Library.}
The initial library contains four complementary, problem-agnostic critics:
\begin{itemize}
    \item \texttt{size\_composition} compares model size, variable and
    constraint types, objective sense, and the number of active objective
    terms.

    \item \texttt{coefficient\_stats} compares summary statistics of objective
    coefficients, nonzero matrix coefficients, and finite row bounds.

    \item \texttt{graph\_structure} treats the constraint matrix as a
    variable--constraint bipartite graph and reports its shape, density,
    nonzero count, and degree statistics.

    \item \texttt{sampled\_constraints} displays a deterministic sample of
    constraints and a short objective snippet, providing local evidence of
    coefficient patterns and row structure.
\end{itemize}

Together, these critics cover nine of the eleven statistics used by the
structural-similarity metric; clustering and modularity are not included in
the initial library. The size and sampled-constraint views provide additional
context beyond the scored statistics.

Each critic is a stand-alone, read-only Python program implemented with
PySCIPOpt \cite{MaherMiltenbergerPedrosoRehfeldtSchwarzSerrano2016}. During Rollout, it receives one diagnostic reference instance and
one instance generated by the current Motif-DAG, then produces a deterministic
Markdown report describing their differences. Critics do not modify instances
or invoke an optimizer, and their textual reports are kept separate from the
batch-level validation scores used for model selection.

The library remains extensible throughout refinement. At each iteration,
Rollout executes the critics inherited from the previous state, after which
the coding agent may revise existing critics or add new ones. Such changes
take effect in the following Rollout.

\subsection{Agent Harness}
\label{sec:agent-harness}

During the \emph{Propose} stage, Claude Code is executed in a sandboxed
workspace with its reasoning effort set to \texttt{high}. The workspace exposes
only the artifacts required to propose the next generator: the Motif-DAG from
the previous iteration, the corresponding rollout context, and the current
motif, linker, and critic libraries. Raw reference instances, held-out
evaluation instances, and unrelated external files are not accessible within
the sandbox. This isolation prevents the agent from directly inspecting target
instances and ensures that its revisions are guided only by the prescribed
rollout feedback and the current generator state. Each \emph{Propose} call is
subject to a wall-clock limit of 10 minutes.

\paragraph{Prompt for the Agent.}
The following prompt instructs the agent to inspect the available rollout
context and revise the Motif-DAG and its component libraries when necessary.

\begin{agentprompt}
You are the proposer in a MILP-instance generation framework. Goal: adjust the current \
motif-DAG so that the instances it generates get closer to the reference (target) distribution.

The current working directory is this iteration's directory. It contains:
- dag.py: the current motif-DAG, defining build_dag() -> MotifDAG. This is the core file you improve.
- motifs/, linkers/: the available motif/linker component library (editable, new files allowed; each file has a docstring and dataclass field descriptions).
- critics/: critic diagnostic scripts (editable, new files allowed; used next round to generate diff reports).
- similarity.json: similarity of last round's generated instances vs target; field meanings are in the evaluation criteria above.
- critic_results/*.md: critics' structured diff reports between target and last round's instances.

Work through the following steps:
1. Read similarity.json and critic_results/, and against the evaluation criteria above find the gap dimension by dimension; attack the dimension that currently scores lowest and drags the product down the most.
2. Read dag.py, motifs/, linkers/ to understand the available components, port connections, and parameters.
3. Edit dag.py (change/add motifs, linkers as needed) so that the DAG returned by build_dag() generates instances closer to the target on the enabled evaluation dimensions.

Empirical rules (from past iterations):
- This loop is a LINEAR RELAY: this round builds on the previous one, with no "keep the historical best" mechanism. So avoid large oscillations -- if similarity.json got worse than an earlier round, the previous step overshot, and you should step back in small increments rather than slamming hard in the opposite direction on the same parameter.
- Difficulty is highly sensitive to a few parameters (graph hub strength / edge count / clique order); adjust only a small number of parameters by small steps at a time, preferring monotone fine-tuning over big jumps.
- You are encouraged to add/refine critics: the existing critic reports only cover some structural features; any feature you care about but that is not covered (especially difficulty-related structural proxies) should be written as a new critic -- it takes effect next round.
- When validating, look at the distribution across many seeds (e.g. sample ~50 seeds and look at the mean/variance of the structural statistics); do not look at a single instance from a fixed seed.

Hard constraints (violations cause this round to be discarded):
- dag.py must define build_dag() and return a MotifDAG; use `from evo2.compiler import MotifDAG`.
- All library imports must be iteration-local: `from motifs.xxx import ...`, `from linkers.xxx import ...`;
  importing evo2.prebuilts.* is forbidden.
- source motifs (e.g. RelationSource) must keep their seed field to guarantee determinism.
- The produced DAG must be compilable by the compiler: acyclic topology, every consumed port has a producer, parameters valid.
- Only modify files inside this directory; do not run the solver or any other long-running command.

When done, make sure dag.py is a valid, compilable motif-DAG.
\end{agentprompt}

\section{Details on Experimental Setup}

\subsection{Dataset Statistics}

The three standard benchmark problem classes used in this paper: Maximum Independent Set (IS), Set Covering (SC), and Combinatorial Auction (CA), are generated following exactly the same procedures as those adopted in prior work \cite{gasse2019exact}. The remaining three problem classes: Item Placement (IP), Workload Appointment (WA), and Anonymous, are drawn from the NeurIPS ML4CO 2021 competition \cite{gasse2022machine}. Summary statistics for these datasets are reported in Table~\ref{tab:dataset-sta}.

\begin{table*}[t]
\caption{Average statistics of the problem instances used in this paper.}
\centering
\resizebox{0.8\textwidth}{!}{
\begin{tabular}{c|ccc}
\toprule
\textbf{Dataset}
& \textbf{Variable Number}
& \textbf{Constraint Number}
& \textbf{NNZ in Coefficient Matrix} \\
\midrule
IS        & 500   & 1948   & 3912   \\
SC        & 1000  & 500    & 25000  \\
CA        & 500   & 194    & 2631   \\ \midrule
IP        & 1083  & 195    & 7440   \\
WA        & 61000 & 64329  & 365514 \\
Anonymous & 92261 & 126621 & 627969 \\
\bottomrule
\end{tabular}
}
\label{tab:dataset-sta}
\end{table*}

\subsection{Details of Similarity Metrics}

\subsubsection{Structural Similarity Metric} 

\begin{table}[htbp]
\caption{Evaluation metrics used in similarity comparison.}
\label{table:stat-metric}
\centering
\resizebox{0.45\textwidth}{!}{
\begin{tabular}{c | c}
\toprule
\textbf{Name} & \textbf{Explanation}     \\ \midrule
coef\_dens & Fraction of non-zero entries in coefficient matrix. \\
cons\_degree\_mean & Mean degree of constraint vertices. \\
cons\_degree\_std & Std of degrees of constraint vertices. \\
var\_degree\_mean & Mean degree of variable vertices. \\
var\_degree\_std & Std of degrees of variance vertices. \\
lhs\_mean & Mean of non-zero entries in coefficient matrix. \\
lhs\_std & Std of non-zero entries in coefficient matrix. \\
rhs\_mean & Mean of RHS values. \\
rhs\_std & Std of RHS values. \\
modularity & Modularity of the graph. \\ 
clustering\_coef & Clustering coefficient of the graph. \\ \bottomrule
\end{tabular}
}
\end{table}

Prior work \citep{geng2023deep, guo2024acm} uses graph-level statistical metrics to evaluate the similarity between generated and target instances. The complete list of metrics is provided in Table~\ref{table:stat-metric}. For each metric, these methods compute the Jensen--Shannon (JS) divergence. Let $JS_i$ denote the JS divergence associated with the $i$-th metric. The corresponding similarity score is defined as
\begin{equation}
    \text{score}_i
    =
    \frac{\max_j JS_j-JS_i}
    {\max_j JS_j-\min_j JS_j}.
\end{equation}
The overall similarity score is then computed by averaging the scores across all 11 metrics:
\begin{equation}
    \text{score}
    =
    \frac{1}{11}\sum_{i=1}^{11}\text{score}_i.
\end{equation}

In our implementation of the \emph{structural metric}, we adapt this approach to measure pairwise similarity rather than similarity between entire distributions. Existing methods rely on JS divergence, which requires sufficiently large sets of instances to obtain stable distributional estimates. In our experimental setting, however, each group may contain only a small number of instances. In such cases, estimates based on JS divergence may exhibit high variance.

To address this issue, we instead employ a Jaccard-style similarity measure. Let $\text{Struct}_i(p)$ denote the value of the $i$-th structural indicator for instance $p$. The pairwise similarity between two instances and the aggregate similarity between two instance sets are defined as follows:
\begin{equation}
\begin{aligned}
    \text{StructMetric}(p,q)
    &=
    \frac{1}{11}
    \sum_{i=1}^{11}
    \frac{
        \min\left(\text{Struct}_i(p),\text{Struct}_i(q)\right)
    }{
        \max\left(\text{Struct}_i(p),\text{Struct}_i(q)\right)
    },\\
    \text{StructMetric}(P,Q)
    &=
    \frac{1}{|P||Q|}
    \sum_{p\in P}
    \sum_{q\in Q}
    \text{StructMetric}(p,q).
\end{aligned}
\end{equation}

\subsubsection{Embedding Similarity Metric}
To evaluate the semantic similarity between the generated and reference instances, we employ an embedding-based similarity metric. Specifically, we use the pretrained MILP embedding model introduced in MILP-Retrieval \cite{yang2025code}, which was trained on a large-scale collection of diverse MILP formulations.

Unlike conventional structural metrics that rely on surface-level graph statistics, the embedding model maps each MILP instance into a continuous latent representation that captures semantic similarities. An important advantage of this representation is its robustness to variations in problem scale: it can identify instances belonging to the same problem class even when they differ substantially in size or complexity.

Formally, let the generated dataset contain $N_1$ instances and the reference dataset contain $N_2$ instances. We first compute the embedding vector of each instance using the pretrained model. Let $\mathbf{e}_i^{(1)}$ denote the embedding vector of the $i$-th generated instance, and let $\mathbf{e}_j^{(2)}$ denote the embedding vector of the $j$-th reference instance. The embedding similarity score, denoted by $s_{\mathrm{embed}}$, is calculated as the average pairwise cosine similarity between the two sets:
\begin{equation}
    s_{\mathrm{embed}}
    =
    \frac{1}{N_1N_2}
    \sum_{i=1}^{N_1}
    \sum_{j=1}^{N_2}
    \cos\left(
        \mathbf{e}_i^{(1)},
        \mathbf{e}_j^{(2)}
    \right).
\end{equation}

\subsubsection{Solving Similarity Metric}

To assess whether the generated instances reproduce the computational difficulty of the target distribution, we compute the solving similarity metric. This metric evaluates the consistency of solver behavior between the generated and target instances, focusing on two key statistics: the average solving time and the average number of branch-and-bound nodes required to reach optimality.

\begin{table*}[t]
\centering
\caption{Hyperparameters and their ranges in Gurobi.}
\label{tab:hyperparameters}
\resizebox{0.8\textwidth}{!}{
\begin{tabular}{l|cccl}
\toprule
Hyperparameter & Category   & Value Type & Selecting Range        & Description \\
\midrule
Heuristics     & MIP        & double     & $[0, 1]$               & Turn MIP heuristics up or down. \\
MIPFocus       & MIP        & integer    & $\{0,1,2,3\}$           & Set the focus of the MIP solver. \\
VarBranch      & MIP        & integer    & $\{-1,0,1,2,3\}$        & Branch variable selection strategy. \\
BranchDir      & MIP        & integer    & $\{-1,0,1\}$            & Branch direction preference. \\
RINS           & MIP        & integer    & $\{-1,0,\dots,20\}$     & RINS heuristic. \\
PartitionPlace & MIP        & integer    & $\{0,1,\dots,31\}$      & Controls when the partition heuristic runs. \\
NodeMethod     & MIP        & integer    & $\{-1,0,1,2\}$          & Method used to solve MIP node relaxations. \\
LPWarmStart    & Simplex    & integer    & $\{0,1,2\}$             & Warm start usage in simplex. \\
PerturbValue   & Simplex    & double     & $[0,0.001]$             & Simplex perturbation magnitude. \\
Presolve       & Presolve   & integer    & $\{-1,0,1,2\}$          & Presolve level. \\
Prepasses      & Presolve   & integer    & $\{-1,0,\dots,20\}$     & Presolve pass limit. \\
Cuts           & MIP Cuts   & integer    & $\{-1,0,1,2,3\}$        & Global cut generation control. \\
CliqueCuts     & MIP Cuts   & integer    & $\{-1,0,1,2\}$          & Clique cut generation. \\
CoverCuts      & MIP Cuts   & integer    & $\{-1,0,1,2\}$          & Cover cut generation. \\
Method         & Other      & integer    & $\{-1,0,1,2,3,4,5\}$    & Algorithm used to solve continuous models. \\
\bottomrule
\end{tabular}
}
\end{table*}

\subsection{Details of Baselines}

For the ``Bowly'' baseline \cite{bowly2020generation}, we use the official implementation available at \url{https://github.com/simonbowly/mip-generators}. This method generates MILP instances according to several user-specified statistical indicators, such as the coefficient-matrix density and the fraction of violated constraints. To provide the required inputs, we implement a script that computes these indicators from the target instances.

For the ``G2MILP'' \cite{geng2023deep} and ``ACM-MILP'' \cite{guo2024acm} baselines, we likewise use the official implementations available at \url{https://github.com/MIRALab-USTC/L2O-g2milp} and \url{https://github.com/Thinklab-SJTU/ACM-MILP}, respectively. We conduct the experiments using the same parameter configurations as those reported in the corresponding papers. For each problem class, 50 instances are used as training data for G2MILP and ACM-MILP. For G2MILP-S and ACM-MILP-S, we use 1,000 training instances for each problem class. The reconstruction ratio is set to 0.1 in all experiments.

\subsection{Details of Downstream Tasks}

\subsubsection{Details of Hyperparameter Tuning on Gurobi}

As described in the main paper, we use the generated MILP instances to tune the hyperparameters of the Gurobi solver and subsequently evaluate the resulting configurations on the reference instance set. The hyperparameter types and search ranges are listed in Table~\ref{tab:hyperparameters}.

\subsubsection{Details of Predict-and-Search Framework}
\label{pns-detail}

The Predict-and-Search (PS) models used in this study follow the architecture and methodology introduced in the original paper \cite{han2023gnn}. We implement the framework using the official codebase available at \url{https://github.com/sribdcn/Predict-and-Search}.

For the solution predictor in PS, we use a Graph Neural Network (GNN) backbone consisting of four half-convolution layers. The model is trained with an initial learning rate of $1\times10^{-3}$ for up to 1,000 epochs. Early stopping is employed to mitigate overfitting.

The performance of the PS framework depends on two sets of hyperparameters: the partial-solution thresholds $(k_0,k_1)$ and the neighborhood radius $\Delta$. Specifically, $k_0$ and $k_1$ specify the numbers of variables fixed to 0 and 1, respectively, in the constructed partial solution, whereas $\Delta$ determines the radius of the trust-region neighborhood explored during the search. For all evaluated datasets (IS, SC, and CA), we set these parameters to
\begin{equation}
    (k_0,k_1,\Delta)=(300,300,15).
\end{equation}

\section{Additional Experiment Results}

\subsection{Generation Efficiency}

We evaluate MIGAR on three problem classes: IS, CA, and SC, to demonstrate its substantial improvement in computational efficiency. Specifically, we measure the total time required to train the model for GNN-based methods or to refine the Motif-DAG for MIGAR, together with the time required to generate 1,000 instances. As reported in Table~\ref{tab:cost}, MIGAR reduces the total computational time by up to 94\% compared with existing methods.

\begin{table}[htbp]
\centering
\caption{Wall-clock cost comparison between MIGAR and prior learning-based methods on the three problem classes (IS, CA, SC). All numbers are in hours.}
\label{tab:cost}
\begin{tabular}{c|ccc}
\toprule
Method & IS & CA & SC \\
\midrule
G2MILP-S~\citep{geng2023deep}     & 7.0 & 10.6 & 2.6 \\
ACM-MILP-S~\citep{guo2024acm}     & 21.7 & 19.8 & 3.9 \\
MIGAR (ours)     & 1.2 & 1.2 & 1.3 \\ \bottomrule
\end{tabular}
\end{table}

\subsection{Results with Different LLMs}

We evaluate the MIGAR framework with different underlying LLMs and report both their performance in Table~\ref{exp-results}. The results indicate that MIGAR's performance is influenced by the capabilities of the underlying LLM, which is expected given the model's role in the generation process. Each experiment is repeated three times, and we report the mean and variance across the three runs. Billed by API, the average cost per experiment using Claude Opus 4.8, GPT 5.5, and DeepSeek V4 Pro is \$18.4, \$9.3, and \$1.4, respectively.

\begin{table*}[t]
    \centering
    \caption{Results of MIGAR using different LLMs.}
    \label{exp-results}
    \small
    \setlength{\tabcolsep}{5.0pt}
    \begin{tabular}{lrrrrrr}
        \toprule
        \multicolumn{7}{@{}l}{\textit{(a) Standard datasets}} \\
        \addlinespace[2pt]
        & \multicolumn{2}{c}{IS}
        & \multicolumn{2}{c}{SC}
        & \multicolumn{2}{c}{CA} \\
        \cmidrule(lr){2-3}
        \cmidrule(lr){4-5}
        \cmidrule(lr){6-7}
        LLM
        & Structural $\uparrow$
        & Embedding $\uparrow$
        & Structural $\uparrow$
        & Embedding $\uparrow$
        & Structural $\uparrow$
        & Embedding $\uparrow$ \\
        \midrule
        Claude Opus 4.8
        & $0.988\pm0.004$
        & $0.986\pm0.006$
        & $0.910\pm0.009$
        & $0.968\pm0.004$
        & $0.984\pm0.004$
        & $0.970\pm0.004$ \\
        GPT 5.5
        & $0.932\pm0.011$ & $0.941\pm0.020$ & $0.905\pm0.017$ & $0.944\pm0.025$ & $0.913\pm0.009$ & $0.967\pm0.016$ \\
        DeepSeek V4 Pro
        & $0.870\pm0.018$ & $0.903\pm0.024$ & $0.824\pm0.017$ & $0.941\pm0.007$ & $0.795\pm0.021$ & $0.811\pm0.025$ \\

        \addlinespace[4pt]
        \midrule
        \multicolumn{7}{@{}l}{\textit{(b) Structurally complex datasets}} \\
        \addlinespace[2pt]
        & \multicolumn{2}{c}{IP}
        & \multicolumn{2}{c}{WA}
        & \multicolumn{2}{c}{Anonymous} \\
        \cmidrule(lr){2-3}
        \cmidrule(lr){4-5}
        \cmidrule(lr){6-7}
        LLM
        & Structural $\uparrow$
        & Embedding $\uparrow$
        & Structural $\uparrow$
        & Embedding $\uparrow$
        & Structural $\uparrow$
        & Embedding $\uparrow$ \\
        \midrule
        Claude Opus 4.8
        & $0.984\pm0.006$
        & $0.995\pm0.002$
        & $0.929\pm0.009$
        & $0.974\pm0.011$
        & $0.930\pm0.017$
        & $0.761\pm0.019$ \\
        GPT 5.5
        & $0.951\pm0.012$ & $0.990\pm0.004$ & $0.914\pm0.015$ & $0.985\pm0.009$ & $0.821\pm0.024$ & $0.773\pm0.047$ \\
        DeepSeek V4 Pro
        & $0.797\pm0.045$ & $0.825\pm0.027$ & $0.842\pm0.039$ & $0.934\pm0.018$ & $0.405\pm0.069$ & $0.634\pm0.052$ \\

        \addlinespace[4pt]
        \midrule
        \multicolumn{7}{@{}l}{\textit{(c) Computational hardness on standard datasets}} \\
        \addlinespace[2pt]
        & \multicolumn{2}{c}{IS}
        & \multicolumn{2}{c}{SC}
        & \multicolumn{2}{c}{CA} \\
        \cmidrule(lr){2-3}
        \cmidrule(lr){4-5}
        \cmidrule(lr){6-7}
        LLM
        & Time (s)
        & B\&B nodes
        & Time (s)
        & B\&B nodes
        & Time (s)
        & B\&B nodes \\
        \midrule
        \textit{Reference}
        & 0.307
        & 14.0
        & 1.731
        & 638.9
        & 0.657
        & 295.9 \\
        \addlinespace[1pt]
        Claude Opus 4.8
        & $0.312\pm0.021$
        & $12.2\pm2.6$
        & $1.769\pm0.060$
        & $659.1\pm12.6$
        & $0.672\pm0.025$
        & $312.3\pm8.1$ \\
        GPT 5.5
        & $0.354\pm0.019$ & $11.7\pm2.4$ & $1.827\pm0.063$ & $791.8\pm31.5$ & $0.667\pm0.041$ & $339.3\pm15.5$ \\
        DeepSeek V4 Pro
        & $0.298\pm0.019$ & $10.4\pm1.6$ & $1.850\pm0.071$ & $765.3\pm26.4$ & $0.696\pm0.043$ & $350.2\pm17.0$ \\
        \bottomrule
    \end{tabular}
\end{table*}

\subsection{Case Study}

MIGAR initializes every problem class with the same seed library and introduces new components only when the critics identify structures that the existing library cannot represent. We present two motifs and two linkers created during the main experiments, together with the modelling gaps that motivated them.

\subsubsection{Example of Generated Motifs}

For Item Placement, the generated instances matched the reference mean variable degree but exhibited substantially greater dispersion. This discrepancy could not be corrected by parameter tuning because the seed
\emph{IncidenceSource} samples incidences independently, coupling degree variance with density. The agent therefore created \emph{RightRegularIncidence} (Listing~\ref{lst:rrinc}). Each right entity selects exactly \texttt{right\_degree} left entities without replacement, while \texttt{right\_degree\_std} introduces controlled variation. Degree dispersion thus becomes an independent parameter.

\begin{lstlisting}[style=motifpy,caption={$\mathsf{RightRegularIncidence}$, a source motif authored on Item Placement. Degree dispersion becomes an explicit parameter rather than a by-product of density.},label={lst:rrinc}]
@dataclass(frozen=True)
class RightRegularIncidence(Source):
    motif_id: str
    out_port: str
    n_left: int
    n_right: int
    right_degree: int = 1
    right_degree_std: float = 0.0
    seed: int = 0
    left_attr_schema: dict = field(default_factory=dict)
    edge_attr_schema: dict = field(default_factory=dict)

    def emit(self, ctx: CompileContext):
        rng = random.Random(self.seed)
        left = tuple(range(self.n_left))
        right = tuple(range(self.n_right))
        inc = []
        for r in right:
            deg = self.right_degree
            if self.right_degree_std > 0:
                raw = rng.gauss(self.right_degree,
                                self.right_degree_std)
                deg = max(1, min(self.n_left,
                                 int(raw + 0.5)))
            for l in rng.sample(left, deg):
                inc.append((l, r))
        ...   # left-coverage repair; outputs(); validate()
        ctx.set(self.out_port, AttributedBipartiteGraph(
            left=left, right=right, incidence=tuple(inc),
            left_attr=self._draw(
                self.left_attr_schema, left, rng),
            edge_attr=self._draw(
                self.edge_attr_schema, inc, rng)))
\end{lstlisting}

A second gap appeared in the same round: the seed
$\mathsf{GroupAggregateConstraint}$ applies one scalar \texttt{weight} and one
scalar \texttt{rhs} to every row, so the generated coefficient and bound
distributions were degenerate. The agent wrote
$\mathsf{WeightedGroupAggregateConstraint}$ (Listing~\ref{lst:wgac}), which
emits $\mathrm{sense}(\sum_{m\in\mathcal{G}(i)} w_{i,m}x_m,\,b_i)$ by reading
$w_{i,m}$ from the upstream graph's \texttt{edge\_attr} and $b_i$ from its
\texttt{left\_attr}. Both distributions thus become quantities the source motif
samples, independently of the topology. Both motifs keep the seed
contract: frozen dataclass, named ports, \texttt{validate}/\texttt{emit}, so
they compose with the unchanged nodes around them.

\begin{lstlisting}[style=motifpy,caption={$\mathsf{WeightedGroupAggregateConstraint}$, a constraint motif authored in the same round. Scalar weight and right-hand side become per-term and per-group lookups.},label={lst:wgac}]
@dataclass(frozen=True)
class WeightedGroupAggregateConstraint(ConstraintMotif):
    motif_id: str
    var_port: str
    group_port: str
    bigraph_port: str
    sense: str = "ge"
    weight_attr: str = "weight"
    rhs_attr: str = "rhs"
    default_weight: float = 1.0
    default_rhs: float = 1.0

    def emit(self, ctx: CompileContext):
        fam = ctx.get(self.var_port)
        groups = ctx.get(self.group_port)
        bg = ctx.get(self.bigraph_port)
        w = bg.edge_attr.get(self.weight_attr, {})
        b = bg.left_attr.get(self.rhs_attr, {})
        for key, members in groups.items():
            lhs = quicksum(
                w.get((key, m), self.default_weight)
                * fam[m] for m in members)
            ctx.add_constraint(
                relate(lhs, self.sense,
                       b.get(key, self.default_rhs)),
                self.motif_id, key)
\end{lstlisting}

\subsubsection{Examples of Generated Linkers}

The following linkers illustrate the separation between motifs and linkers: they modify which variables share a constraint without changing the motif that emits the constraint.

For Maximum Independent Set, most reference constraints were pairwise
exclusions, but a small fraction contained three or four variables. The seed $\mathsf{EdgeGroupLinker}$ cannot reproduce this tail because it maps every edge to a group of exactly two variables. The agent therefore created $\mathsf{DegreeTailGroupLinker}$ (Listing~\ref{lst:1}), which ranks nodes by degree and forms a small number of larger groups from high-degree nodes. The highest-degree hub is reused across several groups to create overlapping wide constraints. This linker is used alongside $\mathsf{EdgeGroupLinker}$ and feeds an unchanged $\mathsf{GroupAggregateConstraint}$.

\begin{lstlisting}[style=motifpy,caption={$\mathsf{DegreeTailGroupLinker}$, which introduces a small tail of overlapping high-degree constraint groups.},label={lst:1}]
@dataclass(frozen=True)
class DegreeTailGroupLinker(Linker):
motif_id: str
graph_port: str
out_port: str
n_triples: int = 13
n_quads: int = 1
hub_repeated_groups: int = 8
def emit(self, ctx: CompileContext):
    graph = ctx.get(self.graph_port)
    deg = {n: 0 for n in graph.nodes}
    for u, v in graph.edges:
        deg[u] += 1
        deg[v] += 1
    rank = sorted(graph.nodes,
                  key=lambda n: (-deg[n], n))
    hub, i, groups = rank[0], 1, {}
    for k in range(self.n_triples):
        if k < self.hub_repeated_groups:
            members = (hub, rank[i], rank[i + 1])
            i += 2
        else:
            members = tuple(rank[i:i + 3])
            i += 3
        groups[("triple", k)] = members
    for k in range(self.n_quads):
        groups[("quad", k)] = tuple(rank[i:i + 4])
        i += 4
    ...   # five-member groups; seed-driven jitter
    ctx.set(self.out_port, groups)
\end{lstlisting}
For the Anonymous dataset, the reference constraint-degree distribution had a heavy tail and clear community structure, whereas the generated constraints were nearly uniform. The agent created $\mathsf{NeighborhoodGroupLinker}$ (Listing~\ref{lst:2}), which maps each node to ${n}\cup\mathcal{N}(n)$, optionally subject to degree bounds. When combined with a scale-free graph source, graph hubs produce wide constraints and leaves produce narrow ones, while overlapping neighborhoods induce community structure.
\begin{lstlisting}[style=motifpy,caption={$\mathsf{NeighborhoodGroupLinker}$, which converts graph neighborhoods into variable-size constraint groups.},label={lst:2}]
@dataclass(frozen=True)
class NeighborhoodGroupLinker(Linker):
motif_id: str
graph_port: str
out_port: str
min_degree: int = 2
max_degree: int | None = None
include_center: bool = True
def emit(self, ctx: CompileContext):
    graph = ctx.get(self.graph_port)
    adj = {n: [] for n in graph.nodes}
    for u, v in graph.edges:
        adj[u].append(v)
        adj[v].append(u)
    groups = {}
    for n in graph.nodes:
        d = len(adj[n])
        if d < self.min_degree:
            continue
        if (self.max_degree is not None
                and d > self.max_degree):
            continue
        head = [n] if self.include_center else []
        groups[n] = tuple(head + adj[n])
    ctx.set(self.out_port, groups)
\end{lstlisting}

These examples highlight two recurring properties. First, although motivated by specific datasets, the generated components remain problem-agnostic and reusable. Second, component creation is uncommon: for two of the three standard problem classes, the agent introduced no new components and relied entirely on parameter tuning and port rewiring within the seed library.

\end{document}